\documentclass[letterpaper]{article} 
\usepackage{aaai2027}  
\usepackage[hyphens]{url}  
\usepackage{graphicx} 
\usepackage{natbib}  
\usepackage{caption} 
\usepackage{booktabs}
\usepackage{amsfonts}
\usepackage{amsmath}
\usepackage{multirow}
\usepackage{makecell}
\usepackage{array}

\title{PathDense: Dense Morphological Representation Learning for Histopathology Foundation Models}
\author{
    Yiyan Luo\textsuperscript{\rm 1}\equalcontrib,
    Minxi Ouyang\textsuperscript{\rm 1,\rm 3}\equalcontrib,
    Taojie Zhu\textsuperscript{\rm 2}\equalcontrib,
    Jiawen Li\textsuperscript{\rm 2},
    Weiming Chen\textsuperscript{\rm 2},\\
    Tian Guan\textsuperscript{\rm 2}\corresponding,
    Yonghong He\textsuperscript{\rm 2,\rm 4,\rm 5}\corresponding
}
\affiliations{
    \textsuperscript{\rm 1}Institute of Data and Information,
    Tsinghua Shenzhen International Graduate School, Tsinghua University\\
    \textsuperscript{\rm 2}Institute of Biopharmaceutical and Health Engineering,\\
    Tsinghua Shenzhen International Graduate School, Tsinghua University\\
    \textsuperscript{\rm 3}Department of Network Intelligence, Pengcheng Laboratory\\
    \textsuperscript{\rm 4}Medical Optical Technology R\&D Center,
    Research Institute of Tsinghua, Pearl River Delta\\
    \textsuperscript{\rm 5}Jinfeng Laboratory\\
    guantian@sz.tsinghua.edu.cn, heyh@sz.tsinghua.edu.cn
}

\begin{document}

\maketitle

\begin{abstract}
Pathology foundation models have achieved strong transferability in computational pathology, especially for ROI- and WSI-level semantic tasks. However, dense histopathology tasks require more than global semantic abstraction: they depend on fine-grained morphological features that preserve local structures, tissue boundaries, and spatial organization. We identify this mismatch as the dense morphology gap, where strong global representations do not necessarily lead to strong dense morphological transfer. To address this problem, we propose PathDense, a dense-oriented pathology foundation encoder that strengthens fine-grained patch-level representation learning while maintaining global pathology semantics. PathDense uses patch-size-8 tokenization, token-role specialization, and cross-patch-size distillation with patch-size-aware overlap-weighted alignment, a balanced summary loss, and EMA-based spatial consistency. Across 18 histopathology segmentation datasets, PathDense improves average dense transfer over leading pathology foundation models with coarser token grids, and further surpasses existing patch-size-8 baselines, suggesting that its advantage is associated not only with denser tokenization but also with improved dense representation learning. Meanwhile, PathDense remains competitive on ROI-level classification and performs competitively on the evaluated WSI-level prediction tasks. Ablations show that fine tokenization, token-role specialization, spatial alignment, the balanced summary loss, and EMA-based spatial consistency jointly contribute to dense transfer. Overall, our results suggest that dense-oriented pretraining can improve segmentation transfer while retaining competitive performance on conventional pathology representation tasks.
\end{abstract}

\section{Introduction}
\label{sec:introduction}

Foundation models have become a central paradigm in computational pathology, enabling transferable representations for region-of-interest (ROI) classification, whole-slide image (WSI) prediction, retrieval, and multimodal pathology analysis. Recent pathology foundation models, including UNI \citep{chen2024uni}, Virchow \citep{vorontsov2024virchow}, Virchow2 \citep{zimmermann2024virchow2}, H-Optimus-0 \citep{saillard2024hoptimus0}, Kaiko \citep{kaiko2024largepathologyfms}, and Lunit's DINO-based encoders \citep{kang2023benchmarking}, have shown strong transferability by scaling Vision Transformer (ViT) architectures \citep{dosovitskiy2021vit} with large-scale histopathology data and self-supervised learning objectives. These encoders are commonly paired with MIL-based WSI aggregators \citep{ilse2018attention,lu2021clam,shao2021transmil,ling2024agent} and often inherit self-supervised paradigms such as DINO \citep{caron2021dino} and DINOv2 \citep{oquab2024dinov2} for global semantic transfer.

\begin{figure}[t]
    \centering
    \includegraphics[width=0.82\linewidth]{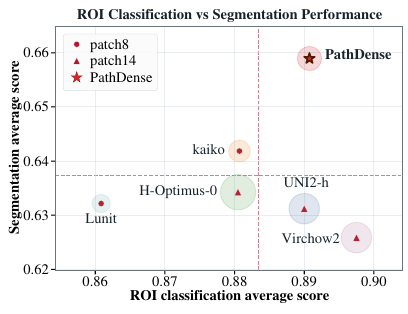}
    \caption{Dense morphology gap analysis.
    Average ROI classification score (balanced accuracy (BACC) and macro-AUC) versus average dense segmentation score (mIoU and mDice) across pathology foundation models. Circle size denotes model scale; dashed lines mark average scores.}
    \label{fig:dense_morphology_gap}
\end{figure}

\begin{figure*}[t]
    \centering
    \includegraphics[width=\textwidth]{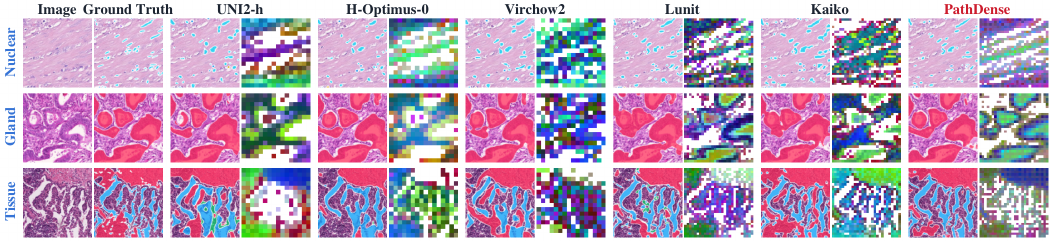}
    \caption{
    Representative dense transfer comparisons across nuclear, gland, and tissue cases. For each model, the left image shows the segmentation prediction and the right image shows the corresponding PCA visualization of patch-token features.
    }
    \label{fig:seg_pca_paired}
\end{figure*}

However, histopathology requires spatially precise morphology beyond global semantic abstraction. Dense tasks such as nuclear, tissue-region, and gland segmentation rely on local structures and boundaries, as reflected in dedicated segmentation systems such as HoVer-Net \citep{graham2019hovernet} and CellViT \citep{horst2024cellvit}. As shown in Fig.~\ref{fig:dense_morphology_gap} and Fig.~\ref{fig:seg_pca_paired}, strong ROI-level transfer does not necessarily imply strong dense segmentation, and different encoders exhibit distinct patch-level feature organization in morphology-sensitive regions. We refer to this mismatch as the \emph{dense morphology gap}: pathology foundation models may learn transferable global representations while retaining insufficiently specialized patch-level features. This view is consistent with recent findings in generic ViTs, where dense feature quality requires explicit preservation during large-scale training \citep{caron2021dino,simeoni2025dinov3}, and CLS-patch specialization can improve dense prediction without sacrificing classification performance \citep{marouani2026cls}. These findings motivate treating dense prediction as an encoder-level representation problem.

We propose \textbf{PathDense}, a dense-oriented pathology foundation encoder for morphology-preserving representation learning. PathDense uses a patch-size-8 student encoder to provide a fine-grained spatial token grid. To mitigate potential interference between global semantic aggregation and local patch preservation, it introduces token-role specialization (TRS) with prefix/patch-specific normalization, LayerScale, and early-block query-key-value (QKV) specialization. To transfer knowledge from strong pathology teachers with coarser token grids, PathDense combines patch-size-aware overlap-weighted alignment (POWA), a balanced summary loss, and EMA-based spatial consistency for cross-patch-size distillation. Multi-resolution training improves robustness to magnification variation and histological heterogeneity.

We evaluate PathDense on 18 histopathology segmentation datasets and compare it with state-of-the-art pathology foundation models, including existing patch-size-8 baselines. PathDense achieves the best average dense transfer, reaching 61.47 mIoU and 70.32 mDice, compared with 59.58 mIoU and 68.79 mDice from the strongest baseline. It also remains competitive on ROI classification and achieves the highest average BACC on the two \emph{eva} WSI evaluation tasks, suggesting that dense-oriented representation learning can improve dense transfer without compromising broader pathology semantics under the evaluated protocols. Our contributions are summarized as follows:
\begin{itemize}
    \item We propose PathDense, a pathology foundation encoder with a patch size of 8 that learns morphology-preserving patch tokens for dense histopathological representation.
    \item We develop POWA to align grids of different patch sizes through overlap pooling and coverage weighting, and combine it with token role specialization and existing distillation losses.
    \item We validate PathDense on 18 histopathology segmentation datasets and ROI- and WSI-level pathology representation tasks, observing stronger dense transfer while preserving competitive semantic transfer.
\end{itemize}

\section{Related Work}
\label{sec:related_work}

\subsection{Pathology Foundation Models}
\label{subsec:pathology_fms}

Pathology foundation models have become a dominant approach for learning transferable histopathology representations. Domain-specific pretraining methods such as CTransPath \citep{wang2022ctranspath} and large-scale systems such as Prov-GigaPath \citep{xu2024provgigapath} demonstrate the value of pathology-specific representation learning at ROI and WSI scales. Models such as UNI \citep{chen2024uni}, Virchow \citep{vorontsov2024virchow}, Virchow2 \citep{zimmermann2024virchow2}, H-Optimus-0 \citep{saillard2024hoptimus0}, Kaiko \citep{kaiko2024largepathologyfms}, Lunit's DINO-based encoders \citep{kang2023benchmarking}, CONCH \citep{lu2024conch}, PLIP \citep{huang2023plip}, DigePath \citep{zhu2025digepath}, and ALICE \citep{li2026alicelearninggeneralpurposepathology} have shown strong transferability across ROI classification, WSI-level prediction, retrieval, biomarker inference, and multimodal pathology tasks. These models use large-scale self-supervised or vision-language pretraining, with evaluations emphasizing global semantic transfer. 

\subsection{Dense Prediction with Pathology Foundation Models}
\label{subsec:dense_pathology}

Dense pathology tasks require representations that preserve local morphology, structural boundaries, and tissue-level context. Task-specific segmentation models such as HoVer-Net \citep{graham2019hovernet} and CellViT \citep{horst2024cellvit} highlight the importance of morphology-aware dense modeling for nuclei and cell-level analysis. Recent benchmarks have begun to evaluate pathology foundation models for dense prediction. PFM-DenseBench \citep{chen2026pfmdensebench} studies token-level representations from 17 pathology foundation models across 18 public segmentation datasets under unified adaptation protocols. Related studies further show that segmentation performance depends on foundation encoders, adaptation strategies, and morphology types, and that classification-oriented features do not always yield optimal dense segmentation performance \citep{ramchandani2026benchmarking}. These works establish dense prediction as an important evaluation axis, but mainly focus on benchmarking existing encoders or downstream adaptation. 

\subsection{Dense-Oriented ViT Representation Learning and Distillation}
\label{subsec:dense_vit_distillation}

Our method is related to dense representation learning in Vision Transformers. ViT-based dense prediction methods such as Segmenter \citep{strudel2021segmenter} show that patch-level transformer embeddings can support semantic segmentation. Self-supervised ViTs such as DINO \citep{caron2021dino} and DINOv2 \citep{oquab2024dinov2} exhibit strong transferability and emergent dense properties, while DINOv3 \citep{simeoni2025dinov3} further identifies dense feature preservation as a key issue in large-scale training. Recent work on CLS-patch interaction shows that class and patch tokens serve different roles; selectively specializing normalization layers and early QKV projections can improve dense prediction without sacrificing classification performance \citep{marouani2026cls}. Teacher-student and multi-teacher distillation methods, such as C-RADIOv4 \citep{ranzinger2026cradiov4}, show that students can inherit complementary capabilities from strong vision teachers. 

\begin{figure*}[t]
    \centering
    \includegraphics[width=\textwidth]{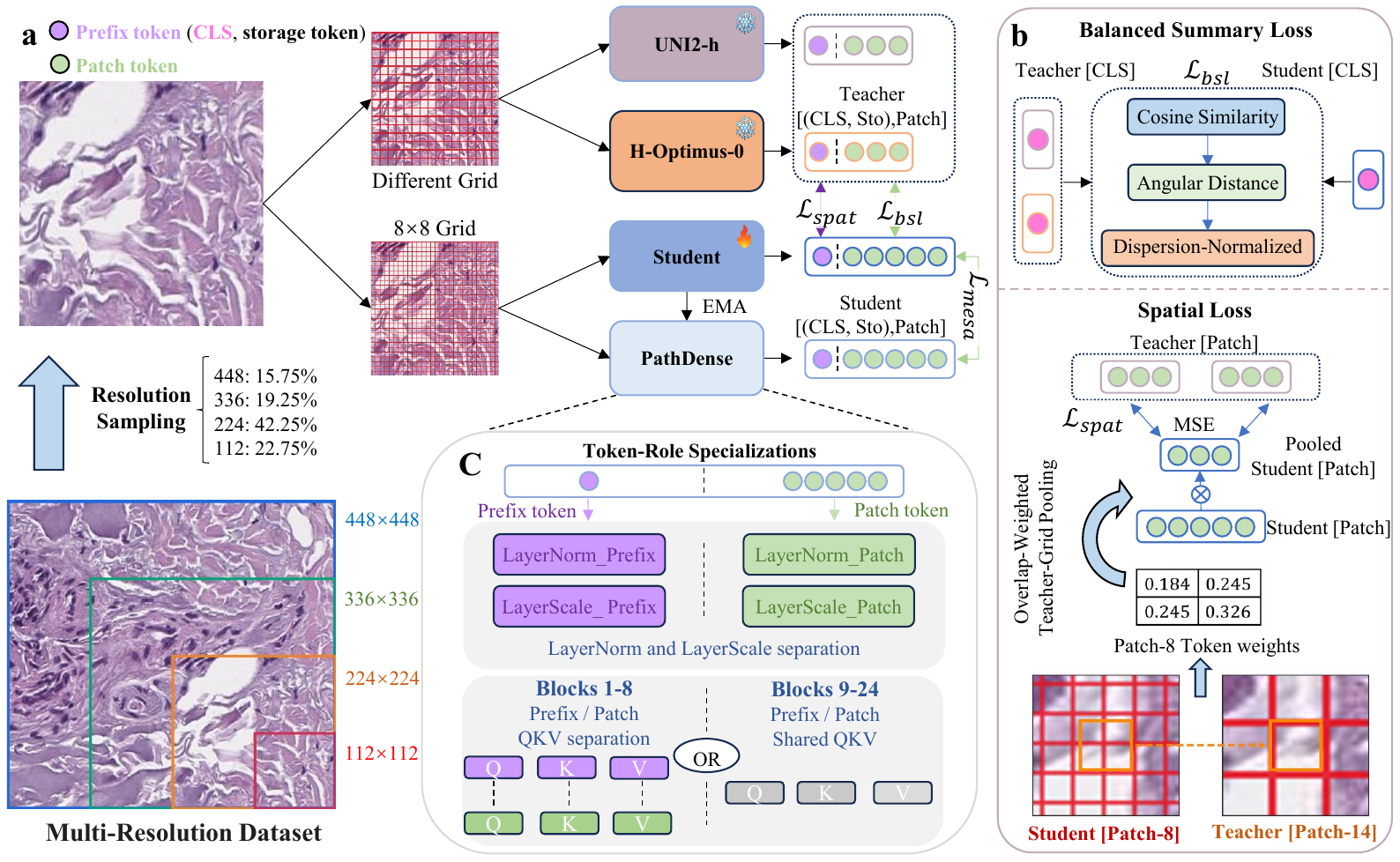}
    \caption{
    Overview of PathDense. (a) Multi-resolution sampling with a patch-size-8 student. (b) CLS and spatial distillation with overlap-weighted alignment. (c) Prefix/patch token-role specialization.
    }
    \label{fig:pathdense_framework}
\end{figure*}

\section{Method}
\label{sec:method}

\subsection{Overview}
\label{subsec:method_overview}

To preserve local morphology and global tissue semantics, PathDense combines a patch-size-8 student trained at multiple resolutions with TRS and cross-patch-size distillation from frozen pathology foundation models (Fig.~\ref{fig:pathdense_framework}). The overall objective combines POWA-based spatial alignment for local morphology transfer, a balanced summary loss for global semantic preservation, and EMA-based spatial consistency for dense patch stabilization.

\subsection{Multi-Resolution Dense Student Encoder}
\label{subsec:patch8}

PathDense adopts a multi-resolution dense student encoder to capture local morphology while retaining broader tissue context. The encoder uses rotary positional encoding to support variable input resolutions. During pretraining, pathology patches at $20\times$ magnification are sampled into target resolutions of $112$, $224$, $336$, and $448$; each mini-batch uses one target resolution, with resolutions switched across training steps. This resolution-homogeneous sampling exposes the model to different fields of view and morphology scales while preserving efficient batched training.

The student encoder uses a patch size of 8, producing token grids from $14\times14$ to $56\times56$. Compared with coarser tokenization, this finer spatial decomposition reduces averaging over small histological structures and provides denser features for morphology-sensitive prediction. Patch tokens preserve local morphological details, whereas prefix tokens, including the CLS token and storage tokens, support global tissue-level aggregation. During teacher-guided training, student and teacher views are sampled from the same context image with controlled spatial shifts; because their patch sizes may differ, their token grids are not directly aligned, motivating the POWA strategy below.

\subsection{Token-Role Specialization}
\label{subsec:token_role_specialization}

In dense pathology representation learning, prefix tokens and patch tokens play different roles. Prefix tokens, including the CLS token and storage tokens, support global semantic aggregation, whereas patch tokens need to preserve local morphology and spatial boundaries. Sharing all transformations between them may couple prefix-token semantic aggregation with dense feature preservation. Building on CLS/patch specialization \citep{marouani2026cls}, PathDense applies the same prefix-specific transformations to both CLS and storage tokens, separately from patch tokens. As shown in Fig.~\ref{fig:pathdense_framework}(c), prefix and patch tokens use separate LayerNorm and LayerScale parameters. In the first $L_{\mathrm{qkv}}=8$ transformer blocks, their QKV projections are also separated to strengthen early role-specific feature formation. In later blocks, QKV projections are shared to maintain token interaction and avoid excessive parameter fragmentation. The CLS token is used for CLS-level distillation, while patch tokens are used for spatial distillation.

\subsection{Cross-Patch-Size Distillation Objective}
\label{subsec:cross_patch_distillation}

PathDense transfers pathology-specific knowledge from frozen teacher encoders to the patch-size-8 student using a spatial alignment loss and two objectives adapted from C-RADIOv4 \citep{ranzinger2026cradiov4}, as shown in Fig.~\ref{fig:pathdense_framework}(b): a balanced summary loss (BSL) $\mathcal{L}_{\mathrm{bsl}}$ for CLS-level semantic alignment, a spatial loss $\mathcal{L}_{\mathrm{spat}}$ for teacher-guided patch-level alignment, and an exponential-moving-average (EMA)-based spatial consistency loss, denoted MESA, $\mathcal{L}_{\mathrm{mesa}}$. In our implementation, UNI2-h and H-Optimus-0 are used as frozen teacher encoders, both with patch size 14. Student features are mapped into each teacher feature space through teacher-specific adapters.

Spatial alignment is nontrivial because the patch-size-8 student and patch-size-14 teachers may observe offset crops, making direct token-wise matching geometrically inconsistent. Each crop is a ViewBox $B=(y_0,y_1,x_0,x_1)$ in a shared context-image coordinate frame, where token regions incorporate the sampled crop offsets. We address alignment with POWA, which pools student patch tokens onto the teacher token grid according to their spatial overlap. Let $R_i^s$ and $R_j^t$ denote the spatial regions of the $i$-th student token and the $j$-th teacher token. Let $\mathcal{N}(j)=\{i: |R_i^s\cap R_j^t|>0\}$. The normalized overlap weight is
\begin{equation}
\alpha_{ij}=\frac{|R_i^s\cap R_j^t|}{\sum_{m\in\mathcal{N}(j)}|R_m^s\cap R_j^t|},\quad i\in\mathcal{N}(j).
\end{equation}
For teacher branch $k$, the aligned student feature is
\begin{equation}
\tilde{\mathbf{z}}^{s,k}_j=\sum_{i\in\mathcal{N}(j)}\alpha_{ij}A_k^{\mathrm{sp}}(\mathbf{z}^s_i),
\end{equation}
where $A_k^{\mathrm{sp}}(\cdot)$ denotes the spatial adapter for teacher $k$. The teacher-guided spatial loss is then defined as
\begin{equation}
\mathcal{L}_{\mathrm{spat}}^{(k)}=\frac{\sum_j c_j\left\|\phi(\tilde{\mathbf{z}}^{s,k}_j)-\phi(\mathbf{z}^{t,k}_j)\right\|_2^2}{\sum_j c_j},
\end{equation}
where $\mathbf{z}^{t,k}_j$ is the teacher patch feature, $c_j=\sum_{m\in\mathcal{N}(j)}|R_m^s\cap R_j^t|/|R_j^t|$ is the teacher-token coverage ratio, and $\phi(\cdot)$ denotes channel-wise RMS normalization. This loss aligns normalized student patch features, after overlap-weighted pooling, with normalized teacher patch features.
For CLS-level alignment, the student CLS token is projected into each teacher CLS feature space and compared with the teacher CLS token using a dispersion-normalized angular distance:
\begin{equation}
\mathcal{L}_{\mathrm{bsl}}^{(k)}=\frac{1}{B}\sum_{b=1}^{B}\frac{\arccos^2\left(\frac{\langle A_k^{\mathrm{sum}}(\mathbf{z}^{s}_{\mathrm{cls},b}),\mathbf{z}^{t,k}_{\mathrm{cls},b}\rangle}{\|A_k^{\mathrm{sum}}(\mathbf{z}^{s}_{\mathrm{cls},b})\|_2\|\mathbf{z}^{t,k}_{\mathrm{cls},b}\|_2}\right)}{\delta_k},
\end{equation}
where $B$ denotes the batch size and $A_k^{\mathrm{sum}}(\cdot)$ is the summary adapter for CLS features. For numerical stability, the cosine similarity inside $\arccos$ is clamped to $[-1+\epsilon, 1-\epsilon]$ with $\epsilon=10^{-6}$. The coefficient $\delta_k$ is a fixed teacher-specific CLS-feature dispersion, estimated offline as the mean squared angular deviation of normalized teacher CLS features from their normalized mean direction.

We further use the MESA loss to stabilize dense patch representations through online--EMA consistency. Unlike $\mathcal{L}_{\mathrm{spat}}$, MESA does not use external teacher features. Instead, for each teacher-adapter branch $k$, both online and EMA student spatial features are projected by the same adapter $A_k^{\mathrm{sp}}$. The EMA view defines the target grid: using the same ViewBox-based area-overlap weights as POWA with $R_j^t$ replaced by $R_j^{\mathrm{ema}}$, online features are pooled to EMA-grid positions. Let $\hat{\mathbf{z}}^{s,k}_j$ and $\hat{\mathbf{z}}^{\mathrm{ema},k}_j$ denote the pooled online feature and the corresponding adapter-projected EMA token. The loss is
\begin{equation}
\mathcal{L}_{\mathrm{mesa}}^{(k)}=\frac{\sum_{j\in\Omega_{\mathrm{ema}}} c_j\left\|\mathrm{LN}(\hat{\mathbf{z}}^{s,k}_j)-\mathrm{LN}(\hat{\mathbf{z}}^{\mathrm{ema},k}_j)\right\|_2^2}{\sum_{j\in\Omega_{\mathrm{ema}}} c_j},
\end{equation}
where $\Omega_{\mathrm{ema}}$ denotes EMA-grid positions with valid overlap, $c_j$ is the corresponding EMA-token coverage ratio, and $\mathrm{LN}(\cdot)$ denotes channel-wise LayerNorm without affine parameters. MESA uses LayerNorm to remove online--EMA mean and scale drift before consistency matching.

The final objective is
\begin{gather}
\mathcal{L}_{\mathrm{branch}}^{(k)}=\lambda_{\mathrm{spat}}\mathcal{L}_{\mathrm{spat}}^{(k)}
+\lambda_{\mathrm{bsl}}\mathcal{L}_{\mathrm{bsl}}^{(k)}
+\lambda_{\mathrm{mesa}}\mathcal{L}_{\mathrm{mesa}}^{(k)}, \\
\mathcal{L}_{\mathrm{distill}}=\sum_{k\in\mathcal{T}}w_k\mathcal{L}_{\mathrm{branch}}^{(k)},
\end{gather}
where $\mathcal{T}$ is the teacher set and $w_k$ is the teacher-branch weight. This objective combines teacher-guided semantic and spatial supervision with the dense consistency imposed by the MESA loss, enabling PathDense to inherit pathology semantics while preserving a fine-grained patch-size-8 representation.

\begin{table*}[t]
\centering
\small
\setlength{\tabcolsep}{2pt}
\begin{tabular*}{0.96\textwidth}{l@{\extracolsep{\fill}}cccccc}
\toprule
\textbf{Dataset} & \textbf{UNI2-h} & \textbf{H-Optimus-0} & \textbf{Virchow2} & \textbf{Lunit} & \textbf{Kaiko} & \textbf{PathDense} \\
Scale/Patch & Huge/14 & Giant/14 & Huge/14 & Small/8 & Base/8 & Large/8 \\
\midrule
\multicolumn{7}{l}{\emph{Nuclear segmentation}} \\
CoNIC2022\textsuperscript{\dag} & 39.00/52.80 & 41.30/55.40 & 38.90/52.70 & 45.10/59.30 & \underline{45.19}/\underline{59.54} & \textbf{48.58}/\textbf{63.00} \\
CoNSeP & \textbf{35.40}/\textbf{46.10} & 33.70/\underline{44.30} & 22.70/29.10 & 27.50/36.40 & 30.41/39.43 & \underline{34.11}/43.72 \\
CPM15\textsuperscript{\dag} & 65.50/76.70 & 67.40/78.10 & 59.90/72.50 & 74.00/83.80 & \underline{74.28}/\underline{83.96} & \textbf{76.01}/\textbf{85.27} \\
CPM17\textsuperscript{\dag} & 78.40/87.30 & 79.50/88.10 & 76.90/86.30 & 81.70/89.50 & \underline{82.25}/\underline{89.88} & \textbf{84.32}/\textbf{91.19} \\
Janowczyk & 58.10/65.40 & 57.40/64.20 & 58.50/65.80 & \underline{59.90}/\underline{67.70} & 58.81/66.12 & \textbf{60.07}/\textbf{67.82} \\
Kumar\textsuperscript{\dag} & 74.20/84.40 & 75.60/85.40 & 67.90/79.90 & \underline{75.70}/\underline{85.50} & 74.77/84.94 & \textbf{77.01}/\textbf{86.42} \\
Lizard\textsuperscript{\dag} & 21.70/29.40 & 22.00/30.00 & 22.20/30.10 & 25.80/35.20 & \underline{27.44}/\underline{37.80} & \textbf{28.02}/\textbf{38.56} \\
NuCLS\textsuperscript{\dag} & 22.10/29.70 & 22.50/30.20 & 21.80/29.30 & 22.20/29.70 & \underline{22.74}/\underline{30.48} & \textbf{22.85}/\textbf{30.56} \\
PanNuke\textsuperscript{\dag} & 49.50/60.90 & \underline{50.90}/\underline{62.00} & 49.60/60.90 & 49.10/60.70 & 50.00/61.41 & \textbf{51.76}/\textbf{62.75} \\
TNBC & 73.60/83.30 & 74.90/84.30 & 72.10/82.10 & 76.30/85.30 & \underline{77.39}/\underline{86.13} & \textbf{79.28}/\textbf{87.54} \\
Nuclear avg. & 51.75/61.60 & 52.52/62.20 & 49.05/58.87 & 53.73/63.31 & \underline{54.33}/\underline{63.97} & \textbf{56.20}/\textbf{65.68} \\
\midrule
\multicolumn{7}{l}{\emph{Tissue segmentation}} \\
BCSS\textsuperscript{\dag} & 24.40/32.50 & 24.10/31.90 & 25.10/33.20 & 23.90/31.90 & \underline{25.23}/\underline{33.58} & \textbf{25.86}/\textbf{34.35} \\
CoCaHis & 83.70/91.00 & 83.90/91.20 & 78.20/87.70 & \underline{84.20}/\underline{91.40} & 83.14/90.73 & \textbf{84.91}/\textbf{91.79} \\
COSAS24 & \underline{74.30}/\underline{85.10} & 72.90/84.20 & \textbf{74.60}/\textbf{85.30} & 70.90/82.90 & 70.92/82.88 & 73.53/84.65 \\
EBHI & 41.80/48.20 & 42.60/48.70 & 40.90/47.60 & 42.10/48.40 & \underline{43.06}/\underline{49.03} & \textbf{43.14}/\textbf{49.08} \\
WSSS4LUAD\textsuperscript{\dag} & 49.30/64.70 & 48.90/63.60 & 43.40/58.90 & 45.70/59.70 & \underline{52.31}/\underline{67.18} & \textbf{54.45}/\textbf{69.26} \\
Tissue avg. & 54.70/64.30 & 54.48/63.92 & 52.44/62.54 & 53.36/62.86 & \underline{54.93}/\underline{64.68} & \textbf{56.38}/\textbf{65.83} \\
\midrule
\multicolumn{7}{l}{\emph{Gland segmentation}} \\
CRAG & \underline{86.40}/\underline{92.60} & \textbf{86.80}/\textbf{92.90} & 85.00/91.80 & 79.50/88.50 & 80.69/89.21 & 85.10/91.89 \\
GlaS & 88.80/\underline{94.10} & \underline{88.90}/\underline{94.10} & 88.80/\underline{94.10} & 85.00/91.90 & 86.76/92.90 & \textbf{90.16}/\textbf{94.82} \\
RINGS & \textbf{88.20}/\textbf{93.70} & \underline{87.90}/\underline{93.50} & 87.70/93.40 & 86.60/92.80 & 87.06/93.03 & 87.22/93.12 \\
Gland avg. & \underline{87.80}/\underline{93.47} & \textbf{87.87}/\textbf{93.50} & 87.17/93.10 & 83.70/91.07 & 84.84/91.71 & 87.49/93.28 \\
\midrule
Average & 58.58/67.66 & 58.96/67.89 & 56.34/65.59 & 58.62/67.81 & \underline{59.58}/\underline{68.79} & \textbf{61.47}/\textbf{70.32} \\
\bottomrule
\end{tabular*}%
\caption{Segmentation with frozen encoders on 18 datasets and category averages. Entries are mIoU/mDice (\%). \dag{} marks datasets with documented or possible TCGA provenance; unmarked datasets form the non-TCGA subset.}
\label{tab:main_segmentation}
\end{table*}

\section{Experiments}

\subsection{Datasets and Evaluation Protocols}
\label{subsec:setup}
PathDense is pretrained on HISTAI \citep{nechaev2025histaiopensourcelargescaleslide} and TCGA \citep{weinstein2013tcga}. HISTAI includes a $20\times$ 768-resolution pool (9,251 WSIs; 2,838,159 tiles) and a 256-resolution subset (10,000 WSIs; 995,962 tiles), totaling 15,625 unique WSIs and 3,473,643 tiles after slide-level deduplication. TCGA contributes 11,162 WSIs and 24,457,904 tiles at 224 resolution.

Pretraining uses four target resolutions, $\{112, 224, 336, 448\}$, sampled with probabilities 22.75\%, 42.25\%, 19.25\%, and 15.75\%, respectively, with all samples in a mini-batch sharing the same target size. Views are generated by random cropping. Only 768-resolution HISTAI tiles are additionally resized to an effective size in $\{768, 384, 192\}$ before cropping as a simple magnification simulation, yielding the valid branches $768 \rightarrow \{112, 224, 336, 448\}$, $384 \rightarrow \{112, 224, 336\}$, $256/224 \rightarrow \{112, 224\}$, and $192 \rightarrow \{112\}$. Under this sampler, the effective training exposure is 67.5\% HISTAI and 32.5\% TCGA.

Downstream evaluation covers three transfer settings. For dense prediction, we use 18 public histopathology segmentation datasets under the frozen PFM-DenseBench protocol \citep{chen2026pfmdensebench}, reporting mIoU and mDice. For semantic transfer, ROI evaluation uses public BACH \citep{aresta2019bach}, CAMEL \citep{xu2019camel}, CRC-100K and CRC-100K-NONORM \citep{kather2019predicting}, CRC-MSI \citep{kather2019deep}, ESCA \citep{tolkach2023artificial}, MHIST \citep{wei2021petri}, and UNITOPATHO \citep{barbano2021unitopatho} datasets, together with a private multicenter gastric dataset used only as an additional semantic-transfer benchmark. ROI linear-probing results are reported with balanced accuracy (BACC) and macro-AUC. WSI prediction follows the \emph{eva} evaluation protocol \citep{kaiko.ai2024eva} on PANDA-small and CAMELYON16-small with BACC, based on the original PANDA \citep{bulten2022artificial} and CAMELYON16 \citep{ehteshami2017diagnostic} datasets. All encoders use the same splits, preprocessing, and downstream heads. Where slide identifiers were available, we excluded slides shared between pretraining and downstream evaluation.

\subsection{Implementation Details}
\label{subsec:implementation_details}

The distillation objective combines the spatial loss, balanced summary loss, and MESA loss with weights 1.0, 1.0, and 0.5, sets all teacher-branch weights to $w_k=1$, and uses an EMA student with decay 0.9995. We optimize with AdamW, learning rate $1\times 10^{-4}$, minimum learning rate $1\times 10^{-6}$, weight decay 0.05, and betas $(0.9, 0.95)$. Training uses a cosine schedule with 10k warm-up steps, gradient clipping at 2.0, bf16 mixed precision, and batch size 16 per GPU. The full pretraining run uses 20 epochs with 5k steps per epoch under distributed data parallelism, and PathDense denotes the 100k-step EMA checkpoint unless otherwise noted.
All experiments are implemented in PyTorch and run on $8\times$ 96 GB Pro 6000 GPUs. PathDense requires about 20.2 wall-clock hours on this setup (approximately 162 GPU-hours).

\subsection{Dense Segmentation Transfer}
\label{subsec:segmentation_results}

We follow the frozen protocol of PFM-DenseBench \citep{chen2026pfmdensebench}, in which the encoder is fixed and only the decoder and segmentation head are trained. Results are reported as paired mIoU/mDice values. Unless otherwise specified, the best result is shown in bold and the second-best result(s) are underlined. Segmentation scores are computed from confusion matrices aggregated over the test set.

Table~\ref{tab:main_segmentation} shows that PathDense achieves the strongest average dense transfer among the compared pathology foundation models. The gains are especially consistent on fine-grained and boundary-sensitive datasets, including CoNIC2022, Lizard, PanNuke, TNBC, and the CPM benchmarks. The same table also reports category-average results for nuclear, tissue, and gland segmentation. PathDense outperforms existing patch-size-8 baselines, supporting the interpretation that the gain is not explained by dense tokenization alone.
The category-average rows show that PathDense leads on nuclear and tissue-region segmentation, where dense representations are most critical for small objects, tissue interfaces, and irregular morphology. On gland segmentation, the strongest large-patch teacher remains slightly ahead, but PathDense stays competitive with a patch-size-8 encoder. This suggests that PathDense mainly improves more challenging dense morphology transfer rather than already saturated tasks.

\subsection{ROI- and WSI-Level Semantic Transfer}
\label{subsec:roi_wsi_results}

We next assess whether the dense-oriented design of PathDense compromises semantic transfer. ROI classification is evaluated under linear probing. Table~\ref{tab:roi_wsi_results} summarizes average ROI classification and WSI prediction results.

\begin{table}[t]
\centering
\small
\setlength{\tabcolsep}{2pt}
\begin{tabular}{llcc}
\toprule
\textbf{Model} & \textbf{Scale/Patch} & \textbf{ROI cls. (\%)} & \textbf{WSI cls. (\%)} \\
\midrule
UNI2-h & Huge/14 & 83.84/94.16 & 75.30 \\
H-Optimus-0 & Giant/14 & 82.40/93.70 & 74.90 \\
Virchow2 & Huge/14 & \textbf{85.11}/\textbf{94.39} & \underline{75.35} \\
Lunit & Small/8 & 79.57/92.60 & 71.90 \\
Kaiko & Base/8 & 82.51/93.63 & 72.70 \\
PathDense & Large/8 & \underline{83.91}/\underline{94.24} & \textbf{76.70} \\
\bottomrule
\end{tabular}
\caption{Average ROI- and WSI-level classification results. ROI cls. reports linear-probing mean BACC/macro-AUC; WSI cls. reports mean BACC.}
\label{tab:roi_wsi_results}
\end{table}

The ROI results show that PathDense remains competitive with leading semantic pathology encoders. On average, it ranks second in both BACC and macro-AUC, closely trailing Virchow2 while outperforming the other patch-size-8 baselines. Thus, the dense segmentation gains reported above are not obtained at the expense of ROI-level semantics. On the two \emph{eva} WSI evaluation tasks, PathDense achieves the highest average BACC among the compared encoders.

\subsection{Ablation Studies}
\label{subsec:ablation_studies}

We conduct ablations on patch size, TRS, spatial alignment, and loss components to separate the effect of dense tokenization from architectural and objective-design choices.

\subsubsection{Effect of Patch Size and TRS}
\label{subsec:ablation_patch_specialization}

To isolate spatial granularity from architectural specialization, we compare student variants with different patch sizes and with or without TRS. Here, TRS denotes prefix/patch-specific normalization and LayerScale together with early-block QKV specialization. Results are reported in Table~\ref{tab:ablation_patch_spec}.

\begin{table}[t]
\centering
\small
\setlength{\tabcolsep}{3pt}
\begin{tabular}{lcc}
\toprule
\textbf{Encoder} & \textbf{Seg. (\%)} & \textbf{ROI cls. (\%)} \\
\midrule
Patch16~w/o TRS & 53.92/62.94 & 75.89/90.77 \\
Patch16~w/\phantom{o} TRS & 54.90/63.96 & 76.78/91.14 \\
Patch14~w/o TRS & 55.06/64.40 & 77.14/91.11 \\
Patch14~w/\phantom{o} TRS & 56.29/65.50 & 77.75/92.08 \\
Patch8\phantom{1}~w/o TRS & \underline{60.61}/\underline{69.56} & \underline{82.18}/\underline{93.18} \\
Patch8\phantom{1}~w/\phantom{o} TRS & \textbf{61.03}/\textbf{69.96} & \textbf{82.46}/\textbf{93.55} \\
\bottomrule
\end{tabular}
\caption{Effect of patch size and TRS at 50k steps. Seg. reports average mIoU/mDice, and ROI cls. reports mean BACC/macro-AUC.}
\label{tab:ablation_patch_spec}
\end{table}

The results suggest that patch size is a major factor in dense segmentation transfer: the patch-size-8 student without TRS already outperforms specialized patch-size-14 and patch-size-16 variants in both mIoU and mDice, supporting finer tokenization as a stronger spatial carrier for morphology-sensitive tasks. TRS yields consistent complementary gains across all patch sizes, improving both segmentation and ROI classification. Together, these results suggest that token granularity and role specialization serve different roles.

\subsubsection{Same-Grid Control}
\label{subsec:same_grid_control}

We next test whether PathDense's gain simply comes from a denser downstream feature grid. Table~\ref{tab:same_grid_control} matches grids by pooling patch-size-8 features to a 16-grid or upsampling patch-size-16 features to an 8-grid before the segmentation head.

\begin{table}[t]
\centering
\small
\setlength{\tabcolsep}{3pt}
\begin{tabular}{llcc}
\toprule
\textbf{Encoder} & \textbf{Grid adaptation} & \textbf{Avg. mIoU (\%)} & \textbf{Avg. mDice (\%)} \\
\midrule
Patch16 & Native 16-grid & 54.90 & 63.96 \\
Patch16 & Upsampled 8-grid & 55.06 & 64.28 \\
\midrule
Patch8 & Pooled 16-grid & \underline{57.43} & \underline{66.40} \\
Patch8 & Native 8-grid & \textbf{61.03} & \textbf{69.96} \\
\bottomrule
\end{tabular}
\caption{Same-grid control for patch-size effects using 50k-step models.}
\label{tab:same_grid_control}
\end{table}

Patch-size-8 remains stronger even when pooled to the 16-grid, whereas upsampling patch-size-16 features yields only marginal gains. This indicates that PathDense's advantage comes from better dense representations rather than feature-grid resolution alone.

\subsubsection{Distillation Objective Ablation}
\label{subsec:ablation_objective}

Each ablation in Table~\ref{tab:ablation_objective} changes one component of the full objective: spatial alignment, the CLS summary loss, or MESA. We compare POWA with bilinear interpolation and resolution-matched distillation (RMD), which reduces the student input resolution to match the teacher token grid. The CLS baseline uses cosine distance between normalized student and teacher CLS features.

\begin{table}[t]
\centering
\small
\setlength{\tabcolsep}{2pt}
\begin{tabular}{lccc cc}
\toprule
\multirow{2}{*}{\textbf{Method}} & \multicolumn{3}{c}{\textbf{Distillation design}} & \multicolumn{2}{c}{\textbf{Transfer}} \\
\cmidrule(lr){2-4}\cmidrule(lr){5-6}
 & \textbf{Align.} & \textbf{CLS} & \textbf{MESA} & \textbf{Seg. (\%)} & \textbf{ROI cls. (\%)} \\
\midrule
Full & POWA & BSL & w/ & \textbf{61.03}/\textbf{69.96} & \underline{82.46}/\textbf{93.55} \\
\midrule
\multicolumn{6}{l}{\emph{Spatial alignment in $\mathcal{L}_{\mathrm{spat}}$}} \\
Bilinear & Bilinear & BSL & w/ & 58.82/67.86 & 81.30/92.96 \\
RMD & RMD & BSL & w/ & 59.02/68.24 & 82.39/\underline{93.52} \\
\midrule
\multicolumn{6}{l}{\emph{CLS-level summary loss}} \\
Cosine & POWA & Cosine & w/ & 59.31/68.34 & 80.11/92.81 \\
\midrule
\multicolumn{6}{l}{\emph{MESA consistency loss}} \\
w/o MESA & POWA & BSL & w/o & \underline{59.63}/\underline{68.78} & \textbf{82.70}/93.28 \\
\bottomrule
\end{tabular}
\caption{Ablation of the spatial alignment rule and loss components using patch-size-8 50k-step models. Seg. reports average mIoU/mDice, and ROI cls. reports mean BACC/macro-AUC. Each ablation changes one component from the 50k full configuration.}
\label{tab:ablation_objective}
\end{table}

Replacing POWA with bilinear interpolation or RMD weakens dense transfer, showing that overlap-aware alignment is important when transferring patch-level supervision across different token grids. Replacing BSL with a plain cosine summary loss reduces both dense segmentation and ROI classification, suggesting that the dispersion normalization in BSL helps preserve global pathology semantics. Removing MESA lowers segmentation performance while keeping ROI classification competitive, suggesting that the EMA spatial consistency term mainly stabilizes morphology-preserving patch representations.

\subsection{Training Dynamics and Encoder Efficiency}
\label{subsec:training_dynamics}

\begin{figure}[t]
  \centering
  \includegraphics[width=\linewidth]{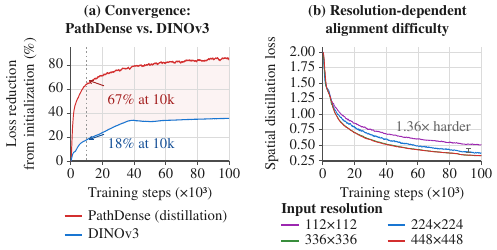}
  \caption{Training dynamics of PathDense.
  (a) Loss reduction under teacher-guided distillation vs. from-scratch DINOv3.
  (b) Spatial distillation loss across resolutions $\{112, 224, 336, 448\}$.}
  \label{fig:training_dynamics}
\end{figure}

With the same architecture and data budget, PathDense reduces loss by 67\% in the first 10k steps, versus 18\% for DINOv3 trained from scratch, and the gap persists throughout training (Fig.~\ref{fig:training_dynamics}(a)). All resolutions converge stably, with higher resolutions converging faster and to lower spatial distillation losses. At convergence, the loss at $112\times112$ is about $1.36$ times that at $448\times448$ (Fig.~\ref{fig:training_dynamics}(b)).

We further report encoder-only cost at $224\times224$ resolution in Table~\ref{tab:encoder_efficiency}, showing that PathDense uses fewer parameters than teacher-scale encoders, while its patch-size-8 token grid incurs higher computation cost than lower-capacity patch-size-8 baselines.

\begin{table}[t]
\centering
\small
\begin{tabular}{lcccc}
\toprule
\textbf{Model} & \textbf{Params} & \textbf{GFLOPs} & \textbf{Latency} & \textbf{FPS} \\
\midrule
UNI2-h & 681M & 185.47 & 13.70 ms & 72.99 \\
H-Optimus-0 & 1135M & 304.17 & 22.56 ms & 44.33 \\
Virchow2 & 631M & 170.07 & 16.00 ms & 62.51 \\
Lunit & 22M & 22.41 & 3.06 ms & 326.62 \\
Kaiko & 86M & 78.15 & 5.60 ms & 178.56 \\
PathDense & 328M & 270.54 & 18.49 ms & 54.09 \\
\bottomrule
\end{tabular}
\caption{Encoder-only computational cost at $224\times224$ input resolution.}
\label{tab:encoder_efficiency}
\end{table}

\subsection{Dense Feature Visualization}

Fig.~\ref{fig:seg_pca_paired} shows segmentation outputs and PCA visualizations of patch-token features on representative nuclear, gland, and tissue cases. PathDense produces predictions closer to the ground truth, whereas competing encoders show noisier local variation or weaker intra-region consistency. These observations are consistent with the same-grid control, suggesting that PathDense learns more morphology-aware dense features rather than relying only on feature-grid density.

\section{Conclusion and Limitations}
\label{sec:discussion_conclusion}

This study shows that dense histopathological transfer requires representations that preserve local morphology in addition to global tissue-level semantics. PathDense addresses this with a patch-size-8 student encoder, token-role specialization, and cross-patch-size distillation, improving segmentation transfer while maintaining competitive ROI- and WSI-level performance. The ablations further show that the gains are not explained by smaller patches alone: spatial alignment, CLS-level semantic alignment, and MESA consistency jointly shape morphology-preserving patch tokens.

\noindent\textbf{Limitations and Future Work.} Finer tokenization increases computational cost; future work may explore efficient dense-token designs and broader robustness evaluation.

\bibliography{aaai2027}

@inproceedings{dosovitskiy2021vit,
  title={An Image is Worth 16x16 Words: Transformers for Image Recognition at Scale},
  author={Dosovitskiy, Alexey and Beyer, Lucas and Kolesnikov, Alexander and Weissenborn, Dirk and Zhai, Xiaohua and Unterthiner, Thomas and Dehghani, Mostafa and Minderer, Matthias and Heigold, Georg and Gelly, Sylvain and Uszkoreit, Jakob and Houlsby, Neil},
  booktitle={International Conference on Learning Representations},
  year={2021}
}

@inproceedings{caron2021dino,
  title={Emerging Properties in Self-Supervised Vision Transformers},
  author={Caron, Mathilde and Touvron, Hugo and Misra, Ishan and J{\'e}gou, Herv{\'e} and Mairal, Julien and Bojanowski, Piotr and Joulin, Armand},
  booktitle={Proceedings of the IEEE/CVF International Conference on Computer Vision},
  pages={9650--9660},
  year={2021}
}

@article{oquab2024dinov2,
  title={DINOv2: Learning Robust Visual Features without Supervision},
  author={Oquab, Maxime and Darcet, Timoth{\'e}e and Moutakanni, Th{\'e}o and Vo, Huy V. and Szafraniec, Marc and Khalidov, Vasil and Fernandez, Pierre and Haziza, Daniel and Massa, Francisco and El-Nouby, Alaaeldin and Assran, Mahmoud and Ballas, Nicolas and Galuba, Wojciech and Howes, Russell and Huang, Po-Yao and Li, Shang-Wen and Misra, Ishan and Rabbat, Michael and Sharma, Vasu and Synnaeve, Gabriel and Xu, Hu and J{\'e}gou, Herv{\'e} and Mairal, Julien and Labatut, Patrick and Joulin, Armand and Bojanowski, Piotr},
  journal={Transactions on Machine Learning Research},
  year={2024}
}

@misc{simeoni2025dinov3,
  title={DINOv3},
  author={Sim{\'e}oni, Oriane and Vo, Huy V. and Seitzer, Maximilian and Baldassarre, Federico and Oquab, Maxime and Jose, Cijo and Khalidov, Vasil and Szafraniec, Marc and Yi, Seungeun and Ramamonjisoa, Micha{\"e}l and Massa, Francisco and Haziza, Daniel and Wehrstedt, Luca and Wang, Jianyuan and Darcet, Timoth{\'e}e and Moutakanni, Th{\'e}o and Sentana, Leonel and Roberts, Claire and Vedaldi, Andrea and Tolan, Jamie and Brandt, John and Couprie, Camille and Mairal, Julien and J{\'e}gou, Herv{\'e} and Labatut, Patrick and Bojanowski, Piotr},
  year={2025},
  eprint={2508.10104},
  archivePrefix={arXiv},
  primaryClass={cs.CV}
}

@article{chen2024uni,
  title={Towards a General-Purpose Foundation Model for Computational Pathology},
  author={Chen, Richard J. and Ding, Tong and Lu, Ming Y. and Williamson, Drew F. K. and Jaume, Guillaume and Chen, Bowen and Zhang, Andrew and Shao, Daniel and Song, Andrew H. and Shaban, Muhammad and others},
  journal={Nature Medicine},
  volume={30},
  pages={850--862},
  year={2024},
  doi={10.1038/s41591-024-02857-3}
}

@article{vorontsov2024virchow,
  title={A Foundation Model for Clinical-Grade Computational Pathology and Rare Cancers Detection},
  author={Vorontsov, Eugene and Bozkurt, Alican and Casson, Adam and Shaikovski, George and Zelechowski, Michal and Liu, Siqi and Severson, Kristen and Zimmermann, Eric and Hall, James and Tenenholtz, Neil and others},
  journal={Nature Medicine},
  volume={30},
  pages={2924--2935},
  year={2024},
  doi={10.1038/s41591-024-03141-0}
}

@misc{zimmermann2024virchow2,
  title={Virchow2: Scaling Self-Supervised Mixed Magnification Models in Pathology},
  author={Zimmermann, Eric and Vorontsov, Eugene and Viret, Julian and Casson, Adam and Zelechowski, Michal and Shaikovski, George and Tenenholtz, Neil and Hall, James and Klimstra, David and Yousfi, Razik and Fuchs, Thomas and Fusi, Nicolo and Liu, Siqi and Severson, Kristen},
  year={2024},
  eprint={2408.00738},
  archivePrefix={arXiv},
  primaryClass={cs.CV}
}

@misc{saillard2024hoptimus0,
  title={H-optimus-0},
  author={Saillard, Charlie and Cahan{\'e}, David and Durand, Eric and Vert, Jean-Philippe},
  year={2024},
  howpublished={Model release},
  url={https://github.com/bioptimus/releases/tree/main/models/h-optimus/v0}
}

@inproceedings{kang2023benchmarking,
  title={Benchmarking Self-Supervised Learning on Diverse Pathology Datasets},
  author={Kang, Mingu and Song, Heon and Park, Seonwook and Yoo, Donggeun and Pereira, S{\'e}rgio},
  booktitle={Proceedings of the IEEE/CVF Conference on Computer Vision and Pattern Recognition},
  year={2023}
}

@misc{kaiko2024largepathologyfms,
  title={Towards Large-Scale Training of Pathology Foundation Models},
  author={{kaiko.ai} and Aben, Nanne and de Jong, Edwin D. and Gatopoulos, Ioannis and K{\"a}nzig, Nicolas and Karasikov, Mikhail and Lagr{\'e}, Axel and Moser, Roman and van Doorn, Joost and Tang, Fei},
  year={2024},
  eprint={2404.15217},
  archivePrefix={arXiv},
  primaryClass={cs.CV}
}

@misc{chen2026pfmdensebench,
  title={To What Extent Do Token-Level Representations from Pathology Foundation Models Improve Dense Prediction?},
  author={Chen, Weiming and Ling, Xitong and Wang, Xidong and Cai, Zhenyang and Guo, Yijia and Fu, Mingxi and Zeng, Ziyi and Ouyang, Minxi and Li, Jiawen and Wang, Yizhi and Guan, Tian and Wang, Benyou and He, Yonghong},
  year={2026},
  eprint={2602.03887},
  archivePrefix={arXiv},
  primaryClass={eess.IV}
}

@misc{ramchandani2026benchmarking,
  title={Benchmarking Computational Pathology Foundation Models for Semantic Segmentation},
  author={Ramchandani, Lavish and Tinaikar, Aashay and Das, Dev Kumar and Garg, Rohit and Thomas, Tijo},
  year={2026},
  eprint={2602.18747},
  archivePrefix={arXiv},
  primaryClass={eess.IV}
}

@misc{marouani2026cls,
  title={Revisiting [CLS] and Patch Token Interaction in Vision Transformers},
  author={Marouani, Alexis and Sim{\'e}oni, Oriane and J{\'e}gou, Herv{\'e} and Bojanowski, Piotr and Vo, Huy V.},
  year={2026},
  eprint={2602.08626},
  archivePrefix={arXiv},
  primaryClass={cs.CV}
}

@misc{ranzinger2026cradiov4,
  title={C-RADIOv4},
  author={Ranzinger, Mike and Heinrich, Greg and McCarthy, Collin and Kautz, Jan and Tao, Andrew and Catanzaro, Bryan and Molchanov, Pavlo},
  year={2026},
  eprint={2601.17237},
  archivePrefix={arXiv},
  primaryClass={cs.CV}
}

@article{lu2024conch,
  title={A Visual-Language Foundation Model for Computational Pathology},
  author={Lu, Ming Y. and Chen, Bowen and Williamson, Drew F. K. and Chen, Richard J. and Liang, Ivy and Ding, Tong and Jaume, Guillaume and Odintsov, Igor and Le, Long Phi and Gerber, Georg and Parwani, Anil V. and Zhang, Andrew and Mahmood, Faisal},
  journal={Nature Medicine},
  volume={30},
  pages={863--874},
  year={2024},
  doi={10.1038/s41591-024-02856-4}
}

@misc{nechaev2025histaiopensourcelargescaleslide,
      title={HISTAI: An Open-Source, Large-Scale Whole Slide Image Dataset for Computational Pathology}, 
      author={Dmitry Nechaev and Alexey Pchelnikov and Ekaterina Ivanova},
      year={2025},
      eprint={2505.12120},
      archivePrefix={arXiv},
      primaryClass={eess.IV},
      url={https://arxiv.org/abs/2505.12120}, 
}

@article{weinstein2013tcga,
    author  = {Weinstein, John N. and Collisson, Eric A. and Mills, Gordon B. and Shaw, Kenna R. and Ozenberger, Brad A.
  and Ellrott, Kyle and Shmulevich, Ilya and Sander, Chris and Stuart, Joshua M.},
    title   = {The Cancer Genome Atlas Pan-Cancer analysis project},
    journal = {Nature Genetics},
    volume  = {45},
    number  = {10},
    pages   = {1113--1120},
    year    = {2013},
    doi     = {10.1038/ng.2764}
  }

@misc{zhu2025digepath,
  title={Subspecialty-Specific Foundation Model for Intelligent Gastrointestinal Pathology},
  author={Zhu, Lianghui and Ling, Xitong and Ouyang, Minxi and Liu, Xiaoping and Guan, Tian and Fu, Mingxi and Cheng, Zhiqiang and Fu, Fanglei and Zeng, Maomao and Liu, Liming and Duan, Song and Huang, Qiang and Xiao, Ying and Li, Jianming and Lu, Shanming and Piao, Zhenghua and Zhu, Mingxi and Jin, Yibo and Xu, Shan and He, Qiming and Wang, Yizhi and Cheng, Junru and Wang, Xuanyu and Xie, Luxi and He, Yonghong},
  year={2025},
  eprint={2505.21928},
  archivePrefix={arXiv},
  primaryClass={eess.IV}
}

@inproceedings{ilse2018attention,
  title={Attention-based Deep Multiple Instance Learning},
  author={Ilse, Maximilian and Tomczak, Jakub and Welling, Max},
  booktitle={Proceedings of the 35th International Conference on Machine Learning},
  pages={2127--2136},
  year={2018},
  volume={80},
  series={Proceedings of Machine Learning Research},
  publisher={PMLR}
}

@article{lu2021clam,
  title={Data-efficient and weakly supervised computational pathology on whole-slide images},
  author={Lu, Ming Y. and Williamson, Drew F. K. and Chen, Tiffany Y. and Chen, Richard J. and Barbieri, Matteo and Mahmood, Faisal},
  journal={Nature Biomedical Engineering},
  volume={5},
  pages={555--570},
  year={2021},
  doi={10.1038/s41551-020-00682-w}
}

@inproceedings{shao2021transmil,
  title={TransMIL: Transformer based Correlated Multiple Instance Learning for Whole Slide Image Classification},
  author={Shao, Zhuchen and Bian, Hao and Chen, Yang and Wang, Yifeng and Zhang, Jian and Ji, Xiangyang and Zhang, Yongbing},
  booktitle={Advances in Neural Information Processing Systems},
  volume={34},
  year={2021}
}

@inproceedings{ling2024agent,
  title={Agent Aggregator with Mask Denoise Mechanism for Histopathology Whole Slide Image Analysis},
  author={Ling, Xitong and Ouyang, Minxi and Wang, Yizhi and Chen, Xinrui and Yan, Renao and Chu, Hongbo and Cheng, Junru and Guan, Tian and Tian, Sufang and Liu, Xiaoping and He, Yonghong},
  booktitle={Proceedings of the 32nd ACM International Conference on Multimedia},
  pages={2795--2803},
  year={2024},
  doi={10.1145/3664647.3681425}
}

@article{graham2019hovernet,
  title={Hover-Net: Simultaneous segmentation and classification of nuclei in multi-tissue histology images},
  author={Graham, Simon and Vu, Quoc Dang and Raza, Shan E. Ahmed and Azam, Ayesha and Tsang, Yee-Wah and Kwak, Jin Tae and Rajpoot, Nasir M.},
  journal={Medical Image Analysis},
  volume={58},
  pages={101563},
  year={2019},
  doi={10.1016/j.media.2019.101563}
}

@article{horst2024cellvit,
  title={CellViT: Vision Transformers for precise cell segmentation and classification},
  author={H{\"o}rst, Fabian and Rempe, Moritz and Heine, Lukas and Seibold, Constantin and Keyl, Julius and Baldini, Giulia and Ugurel, Selma and Siveke, Jens T. and Gr{\"u}nwald, Barbara and Egger, Jan and Kleesiek, Jens},
  journal={Medical Image Analysis},
  volume={94},
  pages={103143},
  year={2024},
  doi={10.1016/j.media.2024.103143}
}

@article{wang2022ctranspath,
  title={Transformer-based unsupervised contrastive learning for histopathological image classification},
  author={Wang, Xiyue and Yang, Sen and Zhang, Jun and Wang, Minghui and Zhang, Jing and Huang, Jun and Yang, Wei and Han, Xiao},
  journal={Medical Image Analysis},
  volume={81},
  pages={102559},
  year={2022},
  doi={10.1016/j.media.2022.102559}
}

@article{xu2024provgigapath,
  title={A whole-slide foundation model for digital pathology from real-world data},
  author={Xu, Hanwen and Usuyama, Naoto and Bagga, Jaspreet and others},
  journal={Nature},
  volume={630},
  pages={181--188},
  year={2024},
  doi={10.1038/s41586-024-07441-w}
}

@article{huang2023plip,
  title={A visual-language foundation model for pathology image analysis using medical Twitter},
  author={Huang, Zhi and Bianchi, Federico and Yuksekgonul, Mert and Montine, Thomas J. and Zou, James},
  journal={Nature Medicine},
  volume={29},
  number={9},
  pages={2307--2316},
  year={2023},
  doi={10.1038/s41591-023-02504-3}
}

@inproceedings{strudel2021segmenter,
  title={Segmenter: Transformer for Semantic Segmentation},
  author={Strudel, Robin and Garcia, Ricardo and Laptev, Ivan and Schmid, Cordelia},
  booktitle={Proceedings of the IEEE/CVF International Conference on Computer Vision},
  pages={7262--7272},
  year={2021}
}

@article{aresta2019bach,
  title={Bach: Grand challenge on breast cancer histology images},
  author={Aresta, Guilherme and Ara{\'u}jo, Teresa and Kwok, Scotty and Chennamsetty, Sai Saketh and Safwan, Mohammed and Alex, Varghese and Marami, Bahram and Prastawa, Marcel and Chan, Monica and Donovan, Michael and others},
  journal={Medical image analysis},
  volume={56},
  pages={122--139},
  year={2019},
  publisher={Elsevier}
}

@inproceedings{xu2019camel,
  title={Camel: A weakly supervised learning framework for histopathology image segmentation},
  author={Xu, Gang and Song, Zhigang and Sun, Zhuo and Ku, Calvin and Yang, Zhe and Liu, Cancheng and Wang, Shuhao and Ma, Jianpeng and Xu, Wei},
  booktitle={Proceedings of the IEEE/CVF International Conference on computer vision},
  pages={10682--10691},
  year={2019}
}

@article{kather2019predicting,
  title={Predicting survival from colorectal cancer histology slides using deep learning: A retrospective multicenter study},
  author={Kather, Jakob Nikolas and Krisam, Johannes and Charoentong, Pornpimol and Luedde, Tom and Herpel, Esther and Weis, Cleo-Aron and Gaiser, Timo and Marx, Alexander and Valous, Nektarios A and Ferber, Dyke and others},
  journal={PLoS medicine},
  volume={16},
  number={1},
  pages={e1002730},
  year={2019},
  publisher={Public Library of Science San Francisco, CA USA}
}

@article{tolkach2023artificial,
  title={Artificial intelligence for tumour tissue detection and histological regression grading in oesophageal adenocarcinomas: a retrospective algorithm development and validation study},
  author={Tolkach, Yuri and Wolgast, Lisa Marie and Damanakis, Alexander and Pryalukhin, Alexey and Schallenberg, Simon and Hulla, Wolfgang and Eich, Marie-Lisa and Schroeder, Wolfgang and Mukhopadhyay, Anirban and Fuchs, Moritz and others},
  journal={The Lancet Digital Health},
  volume={5},
  number={5},
  pages={e265--e275},
  year={2023},
  publisher={Elsevier}
}

@inproceedings{wei2021petri,
  title={A petri dish for histopathology image analysis},
  author={Wei, Jerry and Suriawinata, Arief and Ren, Bing and Liu, Xiaoying and Lisovsky, Mikhail and Vaickus, Louis and Brown, Charles and Baker, Michael and Tomita, Naofumi and Torresani, Lorenzo and others},
  booktitle={International Conference on Artificial Intelligence in Medicine},
  pages={11--24},
  year={2021},
  organization={Springer}
}

@inproceedings{barbano2021unitopatho,
  title={Unitopatho, a labeled histopathological dataset for colorectal polyps classification and adenoma dysplasia grading},
  author={Barbano, Carlo Alberto and Perlo, Daniele and Tartaglione, Enzo and Fiandrotti, Attilio and Bertero, Luca and Cassoni, Paola and Grangetto, Marco},
  booktitle={2021 IEEE International Conference on Image Processing (ICIP)},
  pages={76--80},
  year={2021},
  organization={IEEE}
}

@inproceedings{kaiko.ai2024eva,
    title={eva: Evaluation framework for pathology foundation models},
    author={kaiko.ai and Ioannis Gatopoulos and Nicolas K{\"a}nzig and Roman Moser and Sebastian Ot{\'a}lora},
    booktitle={Medical Imaging with Deep Learning},
    year={2024},
    url={https://openreview.net/forum?id=FNBQOPj18N}
}

@article{bulten2022artificial,
  title={Artificial intelligence for diagnosis and Gleason grading of prostate cancer: the PANDA challenge},
  author={Bulten, Wouter and Kartasalo, Kimmo and Chen, Po-Hsuan Cameron and Str{\"o}m, Peter and Pinckaers, Hans and Nagpal, Kunal and Cai, Yuannan and Steiner, David F and Van Boven, Hester and Vink, Robert and others},
  journal={Nature medicine},
  volume={28},
  number={1},
  pages={154--163},
  year={2022},
  publisher={Nature Publishing Group US New York}
}

@article{ehteshami2017diagnostic,
  title={Diagnostic assessment of deep learning algorithms for detection of lymph node metastases in women with breast cancer},
  author={Ehteshami Bejnordi, Babak and Veta, Mitko and Johannes van Diest, Paul and Van Ginneken, Bram and Karssemeijer, Nico and Litjens, Geert and Van Der Laak, Jeroen AWM and CAMELYON16 consortium and Hermsen, Meyke and Manson, Quirine F and others},
  journal={Jama},
  volume={318},
  number={22},
  pages={2199--2210},
  year={2017}
}

@article{kather2019deep,
  title={Deep learning can predict microsatellite instability directly from histology in gastrointestinal cancer},
  author={Kather, Jakob Nikolas and Pearson, Alexander T and Halama, Niels and J{\"a}ger, Dirk and Krause, Jeremias and Loosen, Sven H and Marx, Alexander and Boor, Peter and Tacke, Frank and Neumann, Ulf Peter and others},
  journal={Nature medicine},
  volume={25},
  number={7},
  pages={1054--1056},
  year={2019},
  publisher={Nature Publishing Group US New York}
}

@misc{li2026alicelearninggeneralpurposepathology,
      title={ALICE: Learning a General-Purpose Pathology Foundation Model from Vision, Vision-Language, and Slide-Level Experts}, 
      author={Jiawen Li and Tian Guan and Huijuan Shi and Xitong Ling and Mingxi Fu and Anjia Han and Chao He and Yonghong He},
      year={2026},
      eprint={2607.09526},
      archivePrefix={arXiv},
      primaryClass={cs.CV},
      url={https://arxiv.org/abs/2607.09526}, 
}

\clearpage
\appendix
\setcounter{secnumdepth}{1}
\setcounter{table}{0}
\setcounter{figure}{0}
\renewcommand{\thetable}{S\arabic{table}}
\renewcommand{\thefigure}{S\arabic{figure}}

\section*{Appendix}

\section{Implementation Details}
\label{app:implementation_details}

Table~\ref{tab:supp_pathdense_arch} summarizes the ViT architecture of PathDense used in the main experiments. The final model is a ViT-Large student with patch size 8 and token-role specialization. The architectural base size is $224\times224$, which corresponds to a $28\times28$ patch grid together with one CLS token and eight storage tokens; actual pretraining uses multi-resolution inputs sampled from $\{112, 224, 336, 448\}$. Following the main setup, token-role specialization applies separate normalization and LayerScale pathways throughout the network, together with dedicated QKV projections in the first 8 transformer blocks.

\paragraph{Reproducibility details.}
All downstream evaluations use fixed train-test splits. Unless otherwise specified, each reported downstream result is produced from one fixed-seed training and evaluation run, with randomness in downstream training and bootstrap resampling controlled by seed 42. The bootstrap confidence intervals are computed over test-set samples and should not be interpreted as repeated-training variance.

\section{Full Segmentation Results}
\label{app:full_segmentation_results}
Tables~\ref{tab:supp_segmentation_ci_miou} and~\ref{tab:supp_segmentation_ci_mdice} report mean bootstrap estimates with 95\% confidence intervals for mIoU and mDice on all 18 segmentation datasets. Table~\ref{tab:supp_non_tcga_segmentation} reports the nine non-TCGA segmentation datasets, which mainly reflect out-of-domain generalization. Table~\ref{tab:supp_tcga_segmentation} reports the nine TCGA-related datasets, which are more indicative of in-domain fitting to TCGA-style pathology distributions. This split is intentionally conservative: because several public datasets do not provide fully traceable slide provenance, any benchmark with possible TCGA overlap or documented TCGA dependence is placed in the TCGA-related group.

\begin{table*}[t]
\centering
\begin{tabular}{ll}
\toprule
\textbf{Property} & \textbf{Value} \\
\midrule
Backbone & ViT-Large \\
Base input size & $224 \times 224$ \\
Training input sizes & $\{112, 224, 336, 448\}$ \\
Patch size & 8 \\
Patch grid at $224^2$ & $28 \times 28$ \\
Embedding dimension & 1024 \\
Transformer depth & 24 \\
Attention heads & 16 \\
MLP ratio & 4.0 \\
Prefix tokens & 1 CLS + 8 storage tokens \\
Positional encoding & RoPE \\
RoPE base & 100.0 \\
Normalization & LayerNorm \\
Bias terms & QKV/proj/FFN bias enabled \\
LayerScale init & $1\times10^{-5}$ \\
\bottomrule
\end{tabular}
\caption{PathDense ViT architecture used in the main experiments.}
\label{tab:supp_pathdense_arch}
\end{table*}

\begin{table*}[t]
\centering
\small
\setlength{\tabcolsep}{1mm}
\begin{tabular}{lcccccc}
\toprule
\textbf{Dataset} & \textbf{UNI2-h} & \textbf{H-Optimus-0} & \textbf{Virchow2} & \textbf{Lunit} & \textbf{Kaiko} & \textbf{PathDense} \\
\midrule
BCSS & \makecell[c]{0.244\\{\small [0.206, 0.295]}} & \makecell[c]{0.241\\{\small [0.203, 0.295]}} & \makecell[c]{0.251\\{\small [0.210, 0.304]}} & \makecell[c]{0.239\\{\small [0.202, 0.291]}} & \makecell[c]{0.252\\{\small [0.213, 0.305]}} & \makecell[c]{0.259\\{\small [0.221, 0.307]}} \\
COSAS24 & \makecell[c]{0.743\\{\small [0.683, 0.803]}} & \makecell[c]{0.729\\{\small [0.673, 0.790]}} & \makecell[c]{0.746\\{\small [0.689, 0.805]}} & \makecell[c]{0.709\\{\small [0.652, 0.768]}} & \makecell[c]{0.709\\{\small [0.650, 0.770]}} & \makecell[c]{0.735\\{\small [0.673, 0.793]}} \\
CRAG & \makecell[c]{0.864\\{\small [0.831, 0.894]}} & \makecell[c]{0.868\\{\small [0.832, 0.901]}} & \makecell[c]{0.850\\{\small [0.816, 0.881]}} & \makecell[c]{0.795\\{\small [0.746, 0.842]}} & \makecell[c]{0.807\\{\small [0.750, 0.855]}} & \makecell[c]{0.851\\{\small [0.802, 0.893]}} \\
CoCaHis & \makecell[c]{0.837\\{\small [0.807, 0.865]}} & \makecell[c]{0.839\\{\small [0.809, 0.867]}} & \makecell[c]{0.782\\{\small [0.727, 0.824]}} & \makecell[c]{0.842\\{\small [0.812, 0.867]}} & \makecell[c]{0.831\\{\small [0.802, 0.858]}} & \makecell[c]{0.849\\{\small [0.820, 0.875]}} \\
CoNIC2022 & \makecell[c]{0.390\\{\small [0.382, 0.399]}} & \makecell[c]{0.413\\{\small [0.404, 0.421]}} & \makecell[c]{0.389\\{\small [0.381, 0.397]}} & \makecell[c]{0.451\\{\small [0.441, 0.460]}} & \makecell[c]{0.452\\{\small [0.443, 0.460]}} & \makecell[c]{0.486\\{\small [0.476, 0.495]}} \\
CoNSeP & \makecell[c]{0.354\\{\small [0.282, 0.456]}} & \makecell[c]{0.337\\{\small [0.266, 0.451]}} & \makecell[c]{0.227\\{\small [0.169, 0.309]}} & \makecell[c]{0.275\\{\small [0.213, 0.375]}} & \makecell[c]{0.304\\{\small [0.221, 0.467]}} & \makecell[c]{0.341\\{\small [0.261, 0.481]}} \\
EBHI & \makecell[c]{0.418\\{\small [0.395, 0.437]}} & \makecell[c]{0.426\\{\small [0.404, 0.445]}} & \makecell[c]{0.409\\{\small [0.388, 0.428]}} & \makecell[c]{0.421\\{\small [0.398, 0.441]}} & \makecell[c]{0.431\\{\small [0.408, 0.451]}} & \makecell[c]{0.431\\{\small [0.409, 0.451]}} \\
GlaS & \makecell[c]{0.888\\{\small [0.867, 0.908]}} & \makecell[c]{0.889\\{\small [0.865, 0.911]}} & \makecell[c]{0.888\\{\small [0.865, 0.907]}} & \makecell[c]{0.850\\{\small [0.817, 0.879]}} & \makecell[c]{0.868\\{\small [0.847, 0.888]}} & \makecell[c]{0.902\\{\small [0.882, 0.917]}} \\
Janowczyk & \makecell[c]{0.581\\{\small [0.559, 0.602]}} & \makecell[c]{0.574\\{\small [0.553, 0.596]}} & \makecell[c]{0.585\\{\small [0.560, 0.610]}} & \makecell[c]{0.599\\{\small [0.577, 0.621]}} & \makecell[c]{0.588\\{\small [0.570, 0.606]}} & \makecell[c]{0.601\\{\small [0.574, 0.631]}} \\
Kumar & \makecell[c]{0.742\\{\small [0.721, 0.748]}} & \makecell[c]{0.756\\{\small [0.739, 0.758]}} & \makecell[c]{0.679\\{\small [0.673, 0.681]}} & \makecell[c]{0.757\\{\small [0.749, 0.762]}} & \makecell[c]{0.748\\{\small [0.741, 0.753]}} & \makecell[c]{0.770\\{\small [0.764, 0.776]}} \\
Lizard & \makecell[c]{0.217\\{\small [0.198, 0.236]}} & \makecell[c]{0.220\\{\small [0.195, 0.243]}} & \makecell[c]{0.222\\{\small [0.200, 0.244]}} & \makecell[c]{0.258\\{\small [0.227, 0.291]}} & \makecell[c]{0.274\\{\small [0.235, 0.317]}} & \makecell[c]{0.280\\{\small [0.239, 0.325]}} \\
NuCLS & \makecell[c]{0.221\\{\small [0.204, 0.261]}} & \makecell[c]{0.225\\{\small [0.207, 0.266]}} & \makecell[c]{0.218\\{\small [0.201, 0.257]}} & \makecell[c]{0.222\\{\small [0.204, 0.263]}} & \makecell[c]{0.227\\{\small [0.209, 0.269]}} & \makecell[c]{0.229\\{\small [0.210, 0.271]}} \\
PanNuke & \makecell[c]{0.495\\{\small [0.484, 0.504]}} & \makecell[c]{0.509\\{\small [0.498, 0.519]}} & \makecell[c]{0.496\\{\small [0.487, 0.506]}} & \makecell[c]{0.491\\{\small [0.480, 0.502]}} & \makecell[c]{0.500\\{\small [0.488, 0.512]}} & \makecell[c]{0.518\\{\small [0.507, 0.528]}} \\
RINGS & \makecell[c]{0.882\\{\small [0.866, 0.898]}} & \makecell[c]{0.879\\{\small [0.864, 0.894]}} & \makecell[c]{0.877\\{\small [0.862, 0.892]}} & \makecell[c]{0.866\\{\small [0.848, 0.884]}} & \makecell[c]{0.871\\{\small [0.856, 0.885]}} & \makecell[c]{0.872\\{\small [0.857, 0.888]}} \\
TNBC & \makecell[c]{0.736\\{\small [0.702, 0.766]}} & \makecell[c]{0.749\\{\small [0.702, 0.785]}} & \makecell[c]{0.721\\{\small [0.694, 0.747]}} & \makecell[c]{0.763\\{\small [0.722, 0.799]}} & \makecell[c]{0.774\\{\small [0.730, 0.812]}} & \makecell[c]{0.793\\{\small [0.755, 0.829]}} \\
WSSS4LUAD & \makecell[c]{0.493\\{\small [0.404, 0.560]}} & \makecell[c]{0.489\\{\small [0.407, 0.553]}} & \makecell[c]{0.434\\{\small [0.353, 0.507]}} & \makecell[c]{0.457\\{\small [0.384, 0.521]}} & \makecell[c]{0.523\\{\small [0.435, 0.591]}} & \makecell[c]{0.545\\{\small [0.445, 0.615]}} \\
CPM15 & \makecell[c]{0.655\\{\small [0.581, 0.742]}} & \makecell[c]{0.674\\{\small [0.583, 0.780]}} & \makecell[c]{0.599\\{\small [0.499, 0.726]}} & \makecell[c]{0.740\\{\small [0.668, 0.830]}} & \makecell[c]{0.743\\{\small [0.665, 0.836]}} & \makecell[c]{0.760\\{\small [0.690, 0.840]}} \\
CPM17 & \makecell[c]{0.784\\{\small [0.754, 0.809]}} & \makecell[c]{0.795\\{\small [0.766, 0.824]}} & \makecell[c]{0.769\\{\small [0.726, 0.805]}} & \makecell[c]{0.817\\{\small [0.789, 0.841]}} & \makecell[c]{0.823\\{\small [0.783, 0.856]}} & \makecell[c]{0.843\\{\small [0.820, 0.859]}} \\
\bottomrule
\end{tabular}%
\caption{Segmentation mIoU with 95\% confidence intervals. Each entry reports mean [95\% CI] on the original metric scale.}
\label{tab:supp_segmentation_ci_miou}
\end{table*}

\begin{table*}[t]
\centering
\small
\setlength{\tabcolsep}{1mm}
\begin{tabular}{lcccccc}
\toprule
\textbf{Dataset} & \textbf{UNI2-h} & \textbf{H-Optimus-0} & \textbf{Virchow2} & \textbf{Lunit} & \textbf{Kaiko} & \textbf{PathDense} \\
\midrule
BCSS & \makecell[c]{0.325\\{\small [0.280, 0.386]}} & \makecell[c]{0.319\\{\small [0.274, 0.379]}} & \makecell[c]{0.332\\{\small [0.282, 0.393]}} & \makecell[c]{0.319\\{\small [0.276, 0.381]}} & \makecell[c]{0.336\\{\small [0.293, 0.395]}} & \makecell[c]{0.343\\{\small [0.303, 0.400]}} \\
COSAS24 & \makecell[c]{0.851\\{\small [0.810, 0.890]}} & \makecell[c]{0.842\\{\small [0.803, 0.882]}} & \makecell[c]{0.853\\{\small [0.815, 0.892]}} & \makecell[c]{0.829\\{\small [0.788, 0.868]}} & \makecell[c]{0.829\\{\small [0.787, 0.870]}} & \makecell[c]{0.846\\{\small [0.804, 0.884]}} \\
CRAG & \makecell[c]{0.926\\{\small [0.907, 0.944]}} & \makecell[c]{0.929\\{\small [0.908, 0.948]}} & \makecell[c]{0.918\\{\small [0.898, 0.936]}} & \makecell[c]{0.885\\{\small [0.854, 0.913]}} & \makecell[c]{0.892\\{\small [0.855, 0.921]}} & \makecell[c]{0.919\\{\small [0.889, 0.943]}} \\
CoCaHis & \makecell[c]{0.910\\{\small [0.893, 0.927]}} & \makecell[c]{0.912\\{\small [0.894, 0.929]}} & \makecell[c]{0.877\\{\small [0.842, 0.902]}} & \makecell[c]{0.914\\{\small [0.896, 0.928]}} & \makecell[c]{0.907\\{\small [0.890, 0.923]}} & \makecell[c]{0.918\\{\small [0.901, 0.933]}} \\
CoNIC2022 & \makecell[c]{0.528\\{\small [0.517, 0.539]}} & \makecell[c]{0.554\\{\small [0.543, 0.564]}} & \makecell[c]{0.527\\{\small [0.516, 0.538]}} & \makecell[c]{0.593\\{\small [0.581, 0.605]}} & \makecell[c]{0.595\\{\small [0.584, 0.606]}} & \makecell[c]{0.630\\{\small [0.619, 0.641]}} \\
CoNSeP & \makecell[c]{0.461\\{\small [0.357, 0.593]}} & \makecell[c]{0.443\\{\small [0.338, 0.598]}} & \makecell[c]{0.291\\{\small [0.210, 0.401]}} & \makecell[c]{0.364\\{\small [0.275, 0.503]}} & \makecell[c]{0.394\\{\small [0.284, 0.593]}} & \makecell[c]{0.437\\{\small [0.326, 0.614]}} \\
EBHI & \makecell[c]{0.482\\{\small [0.465, 0.495]}} & \makecell[c]{0.487\\{\small [0.471, 0.500]}} & \makecell[c]{0.476\\{\small [0.460, 0.489]}} & \makecell[c]{0.484\\{\small [0.467, 0.497]}} & \makecell[c]{0.490\\{\small [0.474, 0.504]}} & \makecell[c]{0.491\\{\small [0.474, 0.504]}} \\
GlaS & \makecell[c]{0.941\\{\small [0.929, 0.952]}} & \makecell[c]{0.941\\{\small [0.928, 0.953]}} & \makecell[c]{0.941\\{\small [0.928, 0.951]}} & \makecell[c]{0.919\\{\small [0.899, 0.935]}} & \makecell[c]{0.929\\{\small [0.917, 0.941]}} & \makecell[c]{0.948\\{\small [0.937, 0.957]}} \\
Janowczyk & \makecell[c]{0.654\\{\small [0.622, 0.682]}} & \makecell[c]{0.642\\{\small [0.611, 0.673]}} & \makecell[c]{0.658\\{\small [0.621, 0.691]}} & \makecell[c]{0.677\\{\small [0.646, 0.706]}} & \makecell[c]{0.661\\{\small [0.635, 0.685]}} & \makecell[c]{0.678\\{\small [0.643, 0.715]}} \\
Kumar & \makecell[c]{0.844\\{\small [0.823, 0.850]}} & \makecell[c]{0.854\\{\small [0.837, 0.858]}} & \makecell[c]{0.799\\{\small [0.787, 0.801]}} & \makecell[c]{0.855\\{\small [0.852, 0.857]}} & \makecell[c]{0.849\\{\small [0.847, 0.852]}} & \makecell[c]{0.864\\{\small [0.861, 0.867]}} \\
Lizard & \makecell[c]{0.294\\{\small [0.265, 0.321]}} & \makecell[c]{0.300\\{\small [0.263, 0.333]}} & \makecell[c]{0.301\\{\small [0.267, 0.332]}} & \makecell[c]{0.352\\{\small [0.307, 0.397]}} & \makecell[c]{0.378\\{\small [0.320, 0.437]}} & \makecell[c]{0.386\\{\small [0.324, 0.448]}} \\
NuCLS & \makecell[c]{0.297\\{\small [0.274, 0.351]}} & \makecell[c]{0.302\\{\small [0.279, 0.357]}} & \makecell[c]{0.293\\{\small [0.271, 0.345]}} & \makecell[c]{0.297\\{\small [0.273, 0.352]}} & \makecell[c]{0.305\\{\small [0.281, 0.360]}} & \makecell[c]{0.306\\{\small [0.282, 0.361]}} \\
PanNuke & \makecell[c]{0.609\\{\small [0.600, 0.617]}} & \makecell[c]{0.620\\{\small [0.611, 0.629]}} & \makecell[c]{0.609\\{\small [0.601, 0.618]}} & \makecell[c]{0.607\\{\small [0.597, 0.616]}} & \makecell[c]{0.614\\{\small [0.604, 0.624]}} & \makecell[c]{0.627\\{\small [0.619, 0.635]}} \\
RINGS & \makecell[c]{0.937\\{\small [0.928, 0.946]}} & \makecell[c]{0.935\\{\small [0.926, 0.944]}} & \makecell[c]{0.934\\{\small [0.925, 0.942]}} & \makecell[c]{0.928\\{\small [0.917, 0.938]}} & \makecell[c]{0.930\\{\small [0.922, 0.938]}} & \makecell[c]{0.931\\{\small [0.922, 0.940]}} \\
TNBC & \makecell[c]{0.833\\{\small [0.807, 0.855]}} & \makecell[c]{0.843\\{\small [0.808, 0.869]}} & \makecell[c]{0.821\\{\small [0.801, 0.841]}} & \makecell[c]{0.853\\{\small [0.823, 0.879]}} & \makecell[c]{0.861\\{\small [0.830, 0.889]}} & \makecell[c]{0.875\\{\small [0.850, 0.900]}} \\
WSSS4LUAD & \makecell[c]{0.647\\{\small [0.525, 0.710]}} & \makecell[c]{0.636\\{\small [0.533, 0.695]}} & \makecell[c]{0.589\\{\small [0.485, 0.656]}} & \makecell[c]{0.597\\{\small [0.520, 0.656]}} & \makecell[c]{0.672\\{\small [0.551, 0.730]}} & \makecell[c]{0.693\\{\small [0.557, 0.754]}} \\
CPM15 & \makecell[c]{0.767\\{\small [0.703, 0.840]}} & \makecell[c]{0.781\\{\small [0.700, 0.868]}} & \makecell[c]{0.725\\{\small [0.643, 0.827]}} & \makecell[c]{0.838\\{\small [0.783, 0.902]}} & \makecell[c]{0.840\\{\small [0.781, 0.906]}} & \makecell[c]{0.853\\{\small [0.801, 0.909]}} \\
CPM17 & \makecell[c]{0.873\\{\small [0.852, 0.890]}} & \makecell[c]{0.881\\{\small [0.862, 0.899]}} & \makecell[c]{0.863\\{\small [0.832, 0.887]}} & \makecell[c]{0.895\\{\small [0.877, 0.910]}} & \makecell[c]{0.899\\{\small [0.874, 0.919]}} & \makecell[c]{0.912\\{\small [0.898, 0.921]}} \\
\bottomrule
\end{tabular}%
\caption{Segmentation mDice with 95\% confidence intervals. Each entry reports mean [95\% CI] on the original metric scale.}
\label{tab:supp_segmentation_ci_mdice}
\end{table*}

\begin{figure*}[t]
\centering
\includegraphics[width=\textwidth]{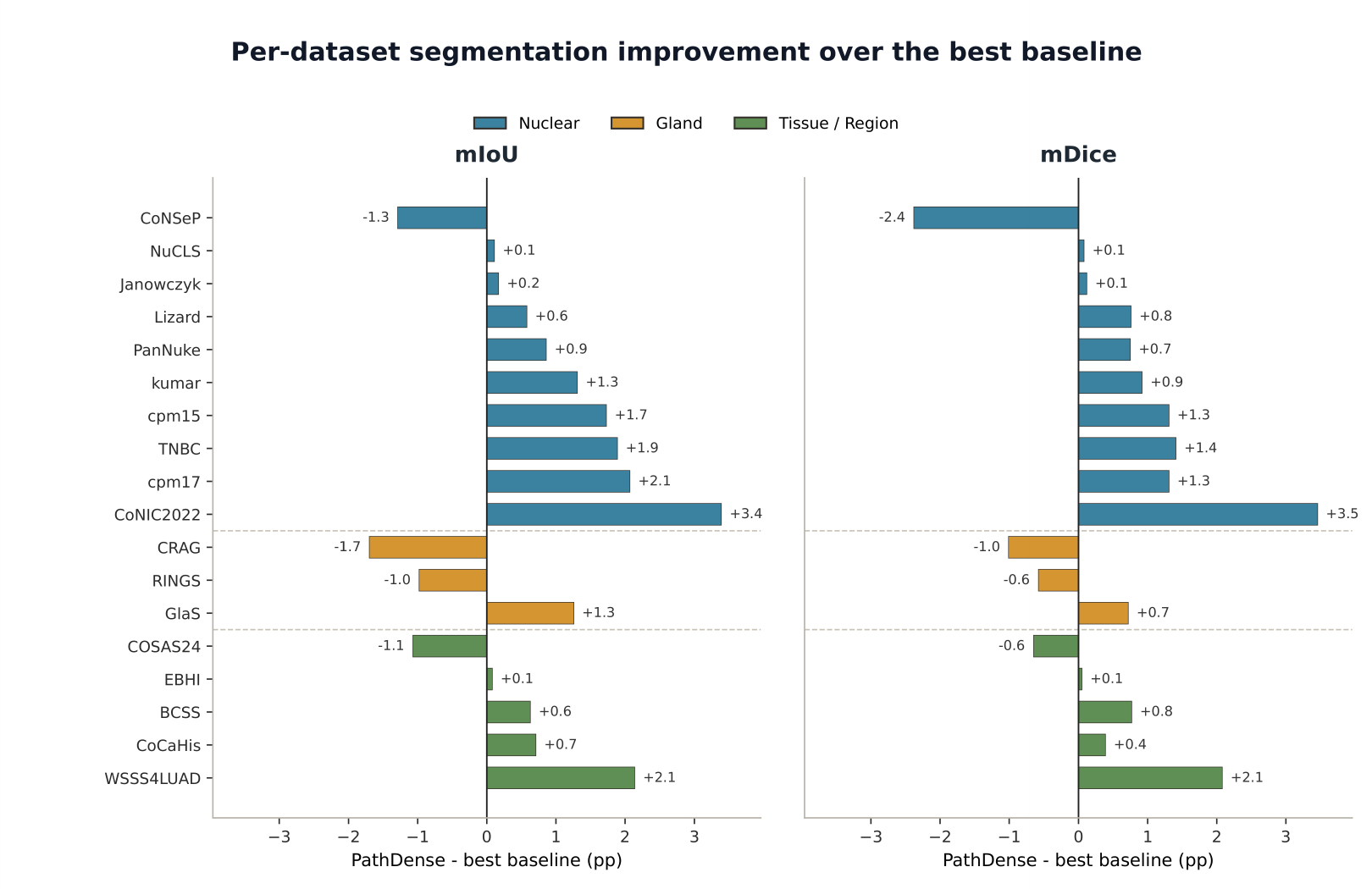}
\caption{Per-dataset segmentation improvement of PathDense over the best baseline. Positive values indicate gains over the best competing model, and colors denote task categories.}
\label{fig:supp_segmentation_per_dataset_improvement}
\end{figure*}

\begin{table*}[t]
\centering
\small
\setlength{\tabcolsep}{2pt}
\begin{tabular}{lcccccc}
\toprule
\textbf{Dataset} & \textbf{UNI2-h} & \textbf{H-Optimus-0} & \textbf{Virchow2} & \textbf{Lunit} & \textbf{Kaiko} & \textbf{PathDense} \\
Scale/Patch & Huge/14 & Giant/14 & Huge/14 & Small/8 & Base/8 & Large/8 \\
\midrule
CoCaHis & 83.70/91.00 & 83.90/91.20 & 78.20/87.70 & \underline{84.20}/\underline{91.40} & 83.14/90.73 & \textbf{84.91}/\textbf{91.79} \\
COSAS24 & \underline{74.30}/\underline{85.10} & 72.90/84.20 & \textbf{74.60}/\textbf{85.30} & 70.90/82.90 & 70.92/82.88 & 73.53/84.65 \\
CRAG & \underline{86.40}/\underline{92.60} & \textbf{86.80}/\textbf{92.90} & 85.00/91.80 & 79.50/88.50 & 80.69/89.21 & 85.10/91.89 \\
EBHI & 41.80/48.20 & 42.60/48.70 & 40.90/47.60 & 42.10/48.40 & \underline{43.06}/\underline{49.03} & \textbf{43.14}/\textbf{49.08} \\
GlaS & 88.80/\underline{94.10} & \underline{88.90}/\underline{94.10} & 88.80/\underline{94.10} & 85.00/91.90 & 86.76/92.90 & \textbf{90.16}/\textbf{94.82} \\
Janowczyk & 58.10/65.40 & 57.40/64.20 & 58.50/65.80 & \underline{59.90}/\underline{67.70} & 58.81/66.12 & \textbf{60.07}/\textbf{67.82} \\
RINGS & \textbf{88.20}/\textbf{93.70} & \underline{87.90}/\underline{93.50} & 87.70/93.40 & 86.60/92.80 & 87.06/93.03 & 87.22/93.12 \\
TNBC & 73.60/83.30 & 74.90/84.30 & 72.10/82.10 & 76.30/85.30 & \underline{77.39}/\underline{86.13} & \textbf{79.28}/\textbf{87.54} \\
CoNSeP & \textbf{35.40}/\textbf{46.10} & 33.70/\underline{44.30} & 22.70/29.10 & 27.50/36.40 & 30.41/39.43 & \underline{34.11}/43.72 \\
\midrule
Average & \underline{70.03}/\underline{77.72} & 69.89/77.49 & 67.61/75.21 & 68.00/76.14 & 68.69/76.61 & \textbf{70.84}/\textbf{78.27} \\
\bottomrule
\end{tabular}%
\caption{Non-TCGA segmentation datasets. These nine datasets are used as a conservative out-of-domain generalization subset. Each entry reports mIoU/mDice, with the best result in bold and the second-best result(s) underlined, following the main paper tables.}
\label{tab:supp_non_tcga_segmentation}
\end{table*}

On the non-TCGA subset, PathDense still achieves the strongest average performance, reaching 70.84 mIoU and 78.27 mDice. This split is more indicative of cross-source generalization because these datasets are conservatively chosen to exclude benchmarks with plausible TCGA dependence. The result suggests that the gain of PathDense is not confined to in-source fitting, but extends to morphology transfer on datasets with different provenance, staining characteristics, and annotation conventions.

\begin{table*}[t]
\centering
\small
\setlength{\tabcolsep}{2pt}
\begin{tabular}{lcccccc}
\toprule
\textbf{Dataset} & \textbf{UNI2-h} & \textbf{H-Optimus-0} & \textbf{Virchow2} & \textbf{Lunit} & \textbf{Kaiko} & \textbf{PathDense} \\
Scale/Patch & Huge/14 & Giant/14 & Huge/14 & Small/8 & Base/8 & Large/8 \\
\midrule
BCSS & 24.40/32.50 & 24.10/31.90 & 25.10/33.20 & 23.90/31.90 & \underline{25.23}/\underline{33.58} & \textbf{25.86}/\textbf{34.35} \\
CoNIC2022 & 39.00/52.80 & 41.30/55.40 & 38.90/52.70 & 45.10/59.30 & \underline{45.19}/\underline{59.54} & \textbf{48.58}/\textbf{63.00} \\
CPM15 & 65.50/76.70 & 67.40/78.10 & 59.90/72.50 & 74.00/83.80 & \underline{74.28}/\underline{83.96} & \textbf{76.01}/\textbf{85.27} \\
CPM17 & 78.40/87.30 & 79.50/88.10 & 76.90/86.30 & 81.70/89.50 & \underline{82.25}/\underline{89.88} & \textbf{84.32}/\textbf{91.19} \\
Kumar & 74.20/84.40 & 75.60/85.40 & 67.90/79.90 & \underline{75.70}/\underline{85.50} & 74.77/84.94 & \textbf{77.01}/\textbf{86.42} \\
Lizard & 21.70/29.40 & 22.00/30.00 & 22.20/30.10 & 25.80/35.20 & \underline{27.44}/\underline{37.80} & \textbf{28.02}/\textbf{38.56} \\
NuCLS & 22.10/29.70 & 22.50/30.20 & 21.80/29.30 & 22.20/29.70 & \underline{22.74}/\underline{30.48} & \textbf{22.85}/\textbf{30.56} \\
PanNuke & 49.50/60.90 & \underline{50.90}/\underline{62.00} & 49.60/60.90 & 49.10/60.70 & 50.00/61.41 & \textbf{51.76}/\textbf{62.75} \\
WSSS4LUAD & 49.30/64.70 & 48.90/63.60 & 43.40/58.90 & 45.70/59.70 & \underline{52.31}/\underline{67.18} & \textbf{54.45}/\textbf{69.26} \\
\midrule
Average & 47.12/57.60 & 48.02/58.30 & 45.08/55.98 & 49.24/59.48 & \underline{50.47}/\underline{60.97} & \textbf{52.10}/\textbf{62.37} \\
\bottomrule
\end{tabular}%
\caption{TCGA-related segmentation datasets. These nine datasets are used as a conservative in-domain subset: any benchmark with documented TCGA dependence or plausible TCGA provenance is included. Each entry reports mIoU/mDice, with the best result in bold and the second-best result(s) underlined, following the main paper tables.}
\label{tab:supp_tcga_segmentation}
\end{table*}

On the TCGA-related subset, PathDense again ranks first on average, with 52.10 mIoU and 62.37 mDice. Because this group includes all datasets with known or plausible TCGA dependence, it should be interpreted as a conservative in-domain fitting analysis rather than a strict leakage-controlled benchmark. Even under this conservative grouping, the table is still useful for showing that PathDense fits TCGA-style morphology more effectively than the compared pathology foundation models.

\section{Full ROI and WSI Classification Results}
\label{app:full_roi_results}

Table~\ref{tab:supp_roi_results} reports the full linear-probing ROI classification results across all 9 datasets in a single table, while also separating TCGA-related and non-TCGA benchmarks for easier provenance-aware reading. Following the conservative principle used for the segmentation analysis, only CRC-MSI and ESCA are grouped as TCGA-related, whereas the remaining ROI datasets are treated as non-TCGA. For brevity, we refer to this benchmark as PMGD (private multicenter gastric dataset) in the supplementary tables. PMGD is a private multicenter gastric epithelial lesion dataset containing 11,449 ROIs of size $2048\times2048$ at 20$\times$ magnification, collected from four anonymized medical institutions, with an 8,014/3,435 train-test split. PMGD cannot be redistributed because of institutional data-use, privacy, and ethics restrictions. It is used only as an additional multi-center semantic transfer benchmark because its gastric epithelial lesion setting is not covered by the public ROI benchmarks; the main conclusions are supported by public segmentation, ROI, and WSI benchmarks. Table~\ref{tab:supp_wsi_results} reports the full WSI-level prediction results across the 2 evaluation datasets. The formatting follows the main paper tables, with the best result in bold and the second-best result(s) underlined.

\begin{table*}[t]
\centering
\small
\setlength{\tabcolsep}{2pt}
\begin{tabular}{lcccccc}
\toprule
\textbf{Dataset} & \textbf{UNI2-h} & \textbf{H-Optimus-0} & \textbf{Virchow2} & \textbf{Lunit} & \textbf{Kaiko} & \textbf{PathDense} \\
Scale/Patch & Huge/14 & Giant/14 & Huge/14 & Small/8 & Base/8 & Large/8 \\
\midrule
\multicolumn{7}{l}{\textit{Non-TCGA}} \\
BACH & \underline{90.83}/\underline{99.29} & 89.17/97.16 & \textbf{92.50}/\textbf{99.39} & 88.33/97.55 & 88.33/98.82 & \underline{90.83}/99.19 \\
CAMEL & 91.44/97.18 & 90.42/96.66 & \textbf{93.81}/\textbf{98.46} & 89.65/95.31 & \underline{92.00}/\underline{97.36} & 91.28/96.79 \\
CRC-100K & \textbf{96.46}/99.50 & 94.61/99.73 & 95.48/99.35 & 94.63/\underline{99.76} & 95.35/\textbf{99.80} & \underline{95.90}/99.67 \\
CRC-100K-NONORM & \underline{95.28}/99.22 & 91.73/\underline{99.64} & 94.65/98.58 & 89.50/99.44 & 92.36/\textbf{99.65} & \textbf{95.60}/99.29 \\
MHIST & 78.67/89.52 & 82.17/90.39 & \textbf{83.02}/\textbf{91.73} & 74.73/84.64 & 81.26/89.40 & \underline{82.28}/\underline{91.46} \\
PMGD & 91.05/99.53 & 91.19/99.40 & \textbf{94.73}/\textbf{99.73} & 83.97/98.69 & \underline{92.57}/\underline{99.54} & 92.45/99.53 \\
UNITOPATHO & \underline{50.46}/83.02 & 48.41/82.32 & \textbf{52.15}/\underline{83.15} & 47.41/\textbf{83.42} & 50.12/82.19 & 48.85/82.11 \\
\midrule
\multicolumn{7}{l}{\textit{TCGA-related}} \\
CRC-MSI & \underline{74.28}/\textbf{83.12} & 70.82/79.97 & 71.76/81.27 & 68.31/77.08 & 69.79/79.59 & \textbf{74.32}/\underline{82.58} \\
ESCA & \underline{86.08}/97.12 & 83.05/\textbf{98.02} & \textbf{87.84}/\underline{97.84} & 79.63/97.50 & 80.82/96.31 & 83.67/97.57 \\
\midrule
Average & 83.84/94.16 & 82.40/93.70 & \textbf{85.11}/\textbf{94.39} & 79.57/92.60 & 82.51/93.63 & \underline{83.91}/\underline{94.24} \\
\bottomrule
\end{tabular}%
\caption{Full linear-probing ROI classification results grouped by data provenance. Each entry reports BACC/macro-AUC, with the best result in bold and the second-best result(s) underlined.}
\label{tab:supp_roi_results}
\end{table*}

\begin{table*}[t]
\centering
\small
\setlength{\tabcolsep}{2pt}
\begin{tabular}{lcccccc}
\toprule
\textbf{Dataset} & \textbf{UNI2-h} & \textbf{H-Optimus-0} & \textbf{Virchow2} & \textbf{Lunit} & \textbf{Kaiko} & \textbf{PathDense} \\
Scale/Patch & Huge/14 & Giant/14 & Huge/14 & Small/8 & Base/8 & Large/8 \\
\midrule
PANDA-small (test) & 65.70 & \underline{67.10} & 64.60 & 64.60 & 64.00 & \textbf{69.90} \\
Camelyon16-small (test) & \underline{84.90} & 82.70 & \textbf{86.10} & 79.20 & 81.40 & 83.50 \\
\midrule
Average & 75.30 & 74.90 & \underline{75.35} & 71.90 & 72.70 & \textbf{76.70} \\
\bottomrule
\end{tabular}
\caption{Full WSI-level prediction results. Each entry reports BACC, with the best result in bold and the second-best result(s) underlined.}
\label{tab:supp_wsi_results}
\end{table*}

\end{document}